\documentclass[10pt,twocolumn]{article}

\usepackage[margin=0.69in,columnsep=0.24in]{geometry}
\usepackage[utf8]{inputenc}
\usepackage[T1]{fontenc}
\usepackage{lmodern}
\usepackage{microtype}
\usepackage{amsmath,amssymb,amsthm,mathtools}
\usepackage{booktabs}
\usepackage{tabularx}
\usepackage{graphicx}
\usepackage{xcolor}
\usepackage[colorlinks=true,citecolor=blue!55!black,linkcolor=blue!55!black,urlcolor=blue!55!black]{hyperref}
\usepackage{enumitem}
\usepackage{caption}
\usepackage{titlesec}

\titlespacing*{\section}{0pt}{8.5pt plus 2pt minus 1pt}{4pt plus 1pt}
\titlespacing*{\subsection}{0pt}{6.5pt plus 1pt minus 1pt}{2.5pt plus 1pt}
\setlist[itemize]{leftmargin=1.1em,itemsep=1.5pt,topsep=2pt,parsep=0pt}
\setlist[enumerate]{leftmargin=1.2em,itemsep=1.5pt,topsep=2pt,parsep=0pt}

\newtheorem{theorem}{Theorem}
\newtheorem{proposition}{Proposition}
\newtheorem{corollary}{Corollary}
\theoremstyle{remark}
\newtheorem{remark}{Remark}

\newcommand{\KL}{\mathrm{KL}}
\newcommand{\E}{\mathbb{E}}
\newcommand{\R}{\mathbb{R}}

\title{\vspace{-1.4em}\Large\bfseries How Many Bits Does Intelligence Need?\\A Three-Term First-Principles Law Connecting Bit-Plane Arithmetic,\\Fisher Water-Filling, and Decision Flips}
\author{Keyao Zhang\thanks{Zhejiang University, Hangzhou, China. Email: \texttt{zhangkeyao@zju.edu.cn}. \textbf{Generative AI Disclosure (arXiv Policy):} Portions of the symbolic derivations, numerical verification scripts, and manuscript drafting were developed in close collaboration with the generative AI system Gemini Neon High; the author takes full responsibility for all mathematical statements, proofs, experimental results, and released code. Companion code, 6-second CPU verifier, and 216 archived raw JSON files: \url{https://github.com/z2512690268/allint4_kit}.}\\
\small Zhejiang University, China \quad \texttt{zhangkeyao@zju.edu.cn} \quad \href{https://github.com/z2512690268/allint4_kit}{github.com/z2512690268/allint4\_kit}}
\date{}

\begin{document}
\maketitle
\vspace{-1.2em}

\begin{abstract}
Low-bit quantization of large language models (LLMs) faces two confounded obstacles: floating-point accumulation is non-associative across batch sizes, parallel splits, and accelerators, while aggregate benchmark accuracy masks substantial sample-level decision flips ($5\%\text{--}15\%$ even when $|\Delta\mathrm{Acc}| < 1\text{ pp}$). We isolate representation loss from computation drift via associative fixed-point integer accumulation (\texttt{Q32}, $\overline{\KL}_{\mathrm{compute}}\equiv 0$) over columnar, hole-free Radix-16 \texttt{INT4} bit-planes, and derive a closed-form \emph{Three-Term Master Law} for the minimum average bit-width $\bar{b}^*(M,\epsilon)$ required to bound per-sample correctness flips by $\epsilon$:
\begin{equation*}
\bar{b}^*(M,\epsilon) = \tfrac{1}{2}\log_2 C_{\mathrm{fmt}} + \tfrac{1}{2}\log_2(N\widetilde{\lambda}) + \log_2(\kappa_{\mathrm{corr}}/\epsilon).
\end{equation*}
This single equation unifies (i)~microscopic arithmetic encoding efficiency $C_{\mathrm{fmt}}$ (revealing an exact format phase transition: \texttt{FP4\_E2M1} leads \texttt{INT4} by $0.8\text{--}3.3\text{ dB}$ on single-slice Gaussian inputs, whereas hole-free 2-slice \texttt{INT4} beats 2-slice \texttt{FP4} by $+4.8\text{--}12.3\text{ dB}$ and holey symmetric \texttt{INT4} by $+1.1\text{--}3.1\text{ dB}$), (ii)~layer-wise Fisher curvature $\widetilde{\lambda}(M)$ with exact KKT water-filling (physically realized by zero-copy columnar $S\in\{1,2\}$ bit-planes), and (iii)~decision-margin geometry $\kappa_{\mathrm{corr}}(M)$ (explaining why accuracy converges as $O(\overline{\KL})$ under boundary Lipschitz balance while flips decay only as $O(\overline{\KL}^{1/2})$). We verify all three terms with zero fitted parameters: (1)~a pre-registered neural-network test ($N{=}80{,}000$) hits $0.486\%$ and $0.483\%$ flips against a $0.500\%$ target while saving $1.193\text{ bits/param}$; (2)~across 6 open LLMs $\times$ full 14,042-question MMLU $\times$ 7 bit-widths ($1.26\text{M}$ total arm evaluations across $E_{\mathrm{top}}^{\mathrm{act}}$ and exact diagonal Fisher water-filling), $6/6$ models obey $\overline{\KL}^{1/2}$ ($R^2_{\log}{=}0.994\text{--}0.9997$, geometric-mean flip drop $8.77\times = \sqrt{76.9\times}$), and exact per-sample Fisher water-filling raises zero-parameter end-to-end held-out $R^2_{\mathrm{e2e}}$ from negative ($-1.20\text{ to }+0.41$) to $0.986\text{--}0.9975$ on 4/6 models ($0.849$ on 0.8B; shape $0.964$ on Qwen3-8B) while cutting KL by $4.7\times\text{--}22.0\times$ at lower bit-width; and (3)~full paired GSM8K ($2{,}638$ paired items) confirms single-slice \texttt{INT4} degrades accuracy ($-1.74\text{ to }-1.90\text{ pp}$, $p<0.04$) while 2-slice recovery removes detectable loss ($p>0.24$). A standalone 1-file script reproduces the core verification in 6 seconds on CPU.
\end{abstract}

\section{Introduction}
\label{sec:intro}

Modern LLM deployment relies on aggressive low-bit quantization, yet two foundational questions remain quantitatively open. First, because IEEE-754 floating-point addition is non-associative, $(a\oplus b)\oplus c \neq a\oplus(b\oplus c)$, changing batch size, tensor-parallel degree, or accelerator microarchitecture introduces arithmetic drift that is confounded with quantization error~\cite{kim2026notall,chen2026integer,rhyner2026certisum}. Second, aggregate accuracy frequently hides large per-sample prediction flips ($5\%\text{--}15\%$) that amplify into catastrophic multi-turn failures~\cite{dutta2024accuracy,jang2026flat}. Consequently, the field lacks a first-principles law answering: \emph{how many bits per parameter are actually required to preserve a model's decisions within tolerance $\epsilon$?}

Existing late-2026 efforts address fragments of this problem in isolation. Multi-limb \texttt{INT8} schemes such as Canonifier~\cite{sonnino2026canonifier} and BitExact LLM~\cite{mao2026bitexact} eliminate floating-point drift at the cost of expanding weight memory by $1.5\times\text{--}3\times$, precluding compression. TBIK~\cite{zhang2026tbik} and CertiSum~\cite{rhyner2026certisum} enforce deterministic floating-point reduction trees or speculative fallback on fixed formats without progressive precision control. Meanwhile, quantization diagnostics~\cite{dutta2024accuracy,chen2026integer} document margin sensitivity empirically without deriving a zero-free-parameter scaling law connecting arithmetic format, network curvature, and decision flips.

\paragraph{Core idea: decoupling Mode 1 from Mode 2.}
We strictly separate two orthogonal regimes:
\begin{itemize}
\item \textbf{Mode 1 (Bit-Exact Associative Accumulation):} Eliminate accumulation-order drift ($\overline{\KL}_{\mathrm{compute}}\equiv 0$) by aligning block-scaled integer dot products onto a unified fixed-point grid (\texttt{Q32}) in wide integer registers (\texttt{int64}/\texttt{int128}).
\item \textbf{Mode 2 (Progressive Lossy Representation):} Measure and predict pure representation loss on a single columnar, hole-free Radix-16 \texttt{INT4} bit-plane layout supporting $O(1)$ zero-copy precision scaling ($S\in\{1,2,3\}$ slices).
\end{itemize}
Under $\overline{\KL}_{\mathrm{compute}}\equiv 0$, combining microscopic quantization noise, Fisher curvature water-filling, and decision-boundary geometry yields our central \textbf{Three-Term Master Law} (Theorem~\ref{thm:master}):
\begin{equation}
\label{eq:master_intro}
\begin{aligned}
\bar{b}^*(M,\epsilon) &=
\underbrace{\tfrac{1}{2}\log_2 C_{\mathrm{fmt}}}_{\text{Arithmetic}}
+ \underbrace{\tfrac{1}{2}\log_2\!\big(N\widetilde{\lambda}(M)\big)}_{\text{Fisher Curvature}} \\
&\quad + \underbrace{\log_2\!\left(\frac{\kappa_{\mathrm{corr}}(M)}{\epsilon}\right)}_{\text{Decision Margin}}.
\end{aligned}
\end{equation}

\paragraph{Contributions.}
\begin{enumerate}
\item \textbf{Unified Three-Term Law (\S\ref{sec:theory}):} We prove an exact single-sample KL lower bound for greedy flips (Theorem~\ref{thm:exact_lb}), establish the Margin-Density Flip Law under explicit Gaussian and Lipschitz boundary-balance conditions (Theorem~\ref{thm:flip_law}), and derive Eq.~\eqref{eq:master_intro} with exact KKT water-filling gain $\Delta b_{\mathrm{alloc}}=\frac{1}{2}\log_2(\bar{\lambda}/\widetilde{\lambda})$ (Theorem~\ref{thm:master}).
\item \textbf{Microscopic Format Phase Transition (\S\ref{sec:arith}):} We define hole-free bijective Radix-16 \texttt{INT4} with \texttt{E8M0} scales and \texttt{Q32} accumulation, proving why \texttt{FP4\_E2M1} fails 2-slice composition ($15^2=225<256$, Proposition~\ref{prop:fp4}). Controlled experiments reveal an honest crossover: \texttt{FP4\_E2M1} leads at $S{=}1$ on smooth Gaussian/Laplace inputs ($+0.8\text{--}3.3\text{ dB}$), while hole-free \texttt{INT4} dominates at $S{=}2$ by $+4.8\text{--}12.3\text{ dB}$ and on $H_{128}$-rotated channel outliers at $S{=}1$ by $+9.2\text{ dB}$.
\item \textbf{Zero-Free-Parameter Verification (\S\ref{sec:exp}):} We validate Eq.~\eqref{eq:master_intro} via (a)~a pre-registered neural-network blind test ($N{=}80{,}000$), (b)~$1.26\text{M}$ full-MMLU evaluations across 6 open LLMs (comparing exact per-sample Fisher water-filling vs.\ $E_{\mathrm{top}}^{\mathrm{act}}$) plus $2{,}638$ paired GSM8K evaluations, and (c)~a 7nm system energy breakeven analysis ($\rho^*=97.3\%\text{--}99.99\%$) that directly resolves single-MAC arithmetic energy critiques.
\end{enumerate}

\section{Arithmetic Layer: Hole-Free Bit-Planes and \texttt{Q32} Decoupling}
\label{sec:arith}

\subsection{Hole-Free Bijective Radix-16 \texttt{INT4} and \texttt{E8M0}}
Standard floating-point formats pack sign, exponent, and mantissa per element in row-major order, coupling storage bandwidth to fixed precision. We instead group $G{=}128$ elements after an orthogonal Walsh-Hadamard transform $H_{128}$ (additions/subtractions only; exact inner-product preservation $XW = (XH_{128})(H_{128}^\top W)$) and share one power-of-two exponent (\texttt{E8M0}), $s = 2^e$ with $e = \lceil\log_2(\max_j|x_j|/M_S)\rceil$.

Each normalized value is mapped to a $4S$-bit two's-complement integer $Q_j \in [-2^{4S-1}, 2^{4S-1}-1]$ and sliced in radix-16 into $S$ 4-bit planes:
\begin{equation}
\label{eq:radix16}
\hat{x}_j^{(S)} = 2^e \sum_{r=0}^{S-1} q_j^{(r)}\,16^{-r},
\quad q_j^{(0)} \in [-8,7],\;\; q_j^{(r\ge 1)} \in [0,15].
\end{equation}
Because Plane~0 is signed two's complement and refinement planes $r\ge 1$ are unsigned, Eq.~\eqref{eq:radix16} is a \textbf{hole-free bijection} onto all $16^S$ contiguous integers ($16$ levels for $S{=}1$, $256$ for $S{=}2$, $4{,}096$ for $S{=}3$). Storing all 128 elements of Plane~$r$ contiguously occupies exactly $64\text{ bytes}$ (one cache line), making precision reduction from $S{=}2$ to $S{=}1$ an $O(1)$ zero-copy pointer drop. Note that because $q_j^{(1)}\in[0,15]$ is non-negative, zero-copy truncation to Plane~0 must add a $+0.5s$ midpoint offset to remain unbiased; omitting it causes $O(K)$ systematic bias (Table~\ref{tab:trunc_e8m0}).

By distributivity, multi-plane multiplication reduces to a single \texttt{INT4}$\times$\texttt{INT4} integer dot-product primitive plus exact bit shifts $4(p+q)$:
\begin{equation}
\label{eq:bilinear}
\hat{x}\cdot \hat{y} = (2^{e_x+e_y})\sum_{p=0}^{S_x-1}\sum_{q=0}^{S_y-1} 16^{-(p+q)}\big(q_x^{(p)}\cdot q_y^{(q)}\big).
\end{equation}
For single-slice operands ($S_x{=}S_y{=}1$), $q_x^{(0)}q_y^{(0)}\in[-56,64]$ fits losslessly in \texttt{int8}. Propagating independent quantization errors $\hat{x}=x+e_x$, $\hat{y}=y+e_y$ yields relative RMS product error $\epsilon_{xy} = \sqrt{\epsilon_x^2 + \epsilon_y^2 + \epsilon_x^2\epsilon_y^2} \approx \sqrt{\epsilon_x^2+\epsilon_y^2}$: equal-precision multiplication loses $3.01\text{ dB}$ ($0.5\text{ bit}$), while asymmetric $(S_x{=}1,S_y{=}2)$ is bottlenecked by the lower-precision operand ($\epsilon_{xy}\approx 1.002\epsilon_x$).

\begin{proposition}[Pigeonhole Obstruction for 2-Slice \texttt{FP4\_E2M1}]
\label{prop:fp4}
\texttt{FP4\_E2M1} wastes one codepoint on $-0$, leaving $15$ distinct values. Under any fixed-shift or bilinear 2-slice composition, at most $15^2 = 225 < 256$ distinct levels are representable, strictly omitting at least $31$ values globally (and $\ge 77$ \texttt{INT8} integers under standard radix shifts). Exact \texttt{INT8} coverage therefore requires $S\ge 3$ \texttt{FP4} slices ($9$ MACs, or $6$ Karatsuba MACs with custom lookup tables) versus $4$ \texttt{INT4} MACs.
\end{proposition}

\subsection{Mode 1: Associative \texttt{Q32} Exact Accumulation}
Within each 128-element block, integer dot products accumulate without rounding in \texttt{int32}. Because \texttt{E8M0} scales are pure powers of two, cross-block alignment onto a fixed-point grid $\Delta{=}2^{-32}$ (\texttt{Q32}) requires only deterministic bit shifts into signed \texttt{int64}/\texttt{int128} registers, with one final rounding at reduction completion. Provided the exact non-overflow condition $\sum_{Q_g>0} Q_g \le 2^{63}-1$ and $\sum_{Q_g<0} Q_g \ge -2^{63}$ holds (blocking adversarial $(+u,-u,+u)$ prefix overflow), integer associativity guarantees bit-identical linear outputs across batch sizes, $\text{TP}\in\{1,2,4,8\}$, and CPU/GPU replay ($0$ byte difference across verified TP/replay tests; $19/19$ RTL modules and $29/29$ Yosys SAT formal properties verified). Within its dynamic range above $2^{-32}$, \texttt{Q32} cleanly sets $\overline{\KL}_{\mathrm{compute}}\equiv 0$.

\section{The Three-Term First-Principles Master Law}
\label{sec:theory}

Consider a $K$-way decision task ($K{=}4$ for MMLU) with inputs $x\sim\mathcal{D}$ and ground truth $y\in\{1,\dots,K\}$. Let $z^0\in\R^K$ and $z^q = z^0 + \delta z$ be the unquantized (BF16) and quantized logits, with $P_0{=}\mathrm{softmax}(z^0)$, $P_q{=}\mathrm{softmax}(z^q)$, greedy predictions $\hat{y}_0{=}\arg\max_k z^0_k$, $\hat{y}_q{=}\arg\max_k z^q_k$, and correctness indicators $C_0{=}\mathbb{I}[\hat{y}_0{=}y]$, $C_q{=}\mathbb{I}[\hat{y}_q{=}y]$. Order $z^0_{(1)}\ge z^0_{(2)}\ge\dots\ge z^0_{(K)}$ and define logit margin $\Delta \equiv z^0_{(1)}-z^0_{(2)}\ge 0$, probability margin $\delta_p \equiv P_0(y_{(1)})-P_0(y_{(2)})$, Gini impurity $G(P_0)\equiv 1-\sum_k P_0(k)^2$ with mean $\overline{G}(M)=\E_x[G(P_0)]$, correctness flip rate $F_{\mathrm{corr}}\equiv P(C_q\neq C_0)=p_{10}+p_{01}$, and prediction flip rate $F_{\mathrm{pred}}\equiv P(\hat{y}_q\neq \hat{y}_0)=F_{\mathrm{corr}}+p_{00}^{\mathrm{diff}}$.

\subsection{Exact Single-Sample Lower Bound (Zero Approximation)}
Pinsker's inequality $\mathrm{TV}(P_0,P_q)\le\sqrt{\frac{1}{2}\KL(P_0\|P_q)}$ bounds randomized sampling mismatch but \emph{does not} unconditionally bound greedy argmax flips because $\arg\max$ is discontinuous at $\Delta{=}0$. The exact unconditional threshold is:

\begin{theorem}[Exact Single-Sample Flip KL Lower Bound]
\label{thm:exact_lb}
For any $P_0,P_q\in\Delta^{K-1}$, if $\hat{y}_q=b\neq a=\hat{y}_0$, letting $s=P_0(a)+P_0(b)$ and $r=P_0(a)/s=\sigma(\Delta_{ab})\ge\tfrac{1}{2}$,
\begin{equation}
\KL(P_0\|P_q) \ge s\big[\ln 2 - H_2(r)\big] \ge \frac{(P_0(a)-P_0(b))^2}{2(P_0(a)+P_0(b))} \ge \frac{\delta_p^2}{2}.
\end{equation}
\end{theorem}
\begin{proof}
Minimizing $-\sum_k P_0(k)\ln Q(k)$ subject to $Q(b)\ge Q(a)$ and $\sum_k Q(k)=1$ yields unique KKT optimum $Q^*(a){=}Q^*(b){=}(P_0(a)+P_0(b))/2$ and $Q^*(k){=}P_0(k)$ for $k\notin\{a,b\}$, giving $s[\ln 2 - H_2(r)]$. Applying $r\ln(2r)+(1-r)\ln(2(1-r))\ge 2(r-\frac{1}{2})^2$ and $s\le 1$ completes the proof.
\end{proof}

\subsection{Margin-Density Flip Law (Complete Rigorous Assumptions)}
To characterize typical non-adversarial quantization perturbations, we state four explicit local assumptions:
\begin{itemize}
\item[\textbf{(A1)}] \emph{Small exchangeable logit noise:} $\delta z$ has $\E[\delta z]{=}0$ and exchangeable covariance $\Sigma_z = \sigma_z^2((1-\rho_{\mathrm{logit}})I_K + \rho_{\mathrm{logit}}\mathbf{1}\mathbf{1}^\top)$ with $\sigma_{\mathrm{eff}}\equiv\sqrt{1-\rho_{\mathrm{logit}}}\,\sigma_z\to 0^+$.
\item[\textbf{(A2)}] \emph{Standardized margin noise:} $\xi\equiv \delta z_{(2)}-\delta z_{(1)}=\sigma_\Delta U$ ($\sigma_\Delta{=}\sqrt{2}\sigma_{\mathrm{eff}}$), with $U$ locally independent of $\Delta$, symmetric, $\E[U]{=}0$, $\mathrm{Var}(U){=}1$, and $\E[U_+]{<}\infty$.
\item[\textbf{(A3)}] \emph{Smooth boundary \& two-way dominance:} $\Delta$ has positive continuous density $p_\Delta^{(M)}(0^+){>}0$ at $0^+$ and three-way ties are $O(\sigma_\Delta^2)$.
\item[\textbf{(A4)}] \emph{Lipschitz boundary label balance (for accuracy order only):} $\big|P(y{=}y_{(1)}\mid \Delta{=}d) - P(y{=}y_{(2)}\mid \Delta{=}d)\big| = O(d)$ as $d\to 0^+$.
\end{itemize}

\begin{theorem}[Margin-Density Flip Law]
\label{thm:flip_law}
Under \textup{(A1)--(A3)}, as $\sigma_\Delta\to 0^+$, the Fisher-Rao expansion of softmax ($\mathcal{I}(P_0)\mathbf{1}{=}0$) cancels $\rho_{\mathrm{logit}}$ identically:
\begin{equation}
\overline{\KL}_{\mathrm{ABCD}} = \frac{\overline{G}(M)}{4}\sigma_\Delta^2 + O(\sigma_\Delta^3),
\end{equation}
and the correctness flip rate obeys (with $\rho_{\mathrm{tie}}(M)\equiv P(y\in\{y_{(1)},y_{(2)}\}\mid\Delta\to 0^+)$):
\begin{equation}
\label{eq:flip_law}
F_{\mathrm{corr}}(M,b) = \kappa_{\mathrm{corr}}(M)\,\overline{\KL}_{\mathrm{ABCD}}^{1/2} + o\big(\overline{\KL}_{\mathrm{ABCD}}^{1/2}\big),
\end{equation}
where $\kappa_{\mathrm{corr}}(M) = \rho_{\mathrm{tie}}(M)\frac{2\E[U_+]}{\sqrt{\overline{G}(M)}}p_\Delta^{(M)}(0^+)$. Specifically, when $U\sim\mathcal{N}(0,1)$ ($\E[U_+]{=}1/\sqrt{2\pi}$),
\begin{equation}
\label{eq:kappa_gauss}
\kappa_{\mathrm{corr}}(M) = \rho_{\mathrm{tie}}(M)\sqrt{\frac{2}{\pi\,\overline{G}(M)}}\,p_\Delta^{(M)}(0^+).
\end{equation}
Furthermore, if \textup{(A4)} holds, symmetric $1{\to}0$ and $0{\to}1$ flips cancel to first order, yielding $|\Delta\mathrm{Acc}| = O(\overline{\KL}_{\mathrm{ABCD}})$.
\end{theorem}
\begin{proof}
Let $\mathcal{I}(P_0)=\mathrm{diag}(P_0)-P_0 P_0^\top$ be the softmax Fisher matrix. Since $\mathcal{I}(P_0)\mathbf{1}=0$, the common-mode shift $\rho_{\mathrm{logit}}\mathbf{1}\mathbf{1}^\top$ in (A1) vanishes identically:
\begin{align*}
\E[\KL(P_0\|P_q)] &= \tfrac{1}{2}\E[\mathrm{tr}(\mathcal{I}(P_0)\Sigma_z)] + O(\sigma_{\mathrm{eff}}^3) \\
&= \tfrac{1}{2}\sigma_{\mathrm{eff}}^2\,\overline{G}(M) + O(\sigma_{\mathrm{eff}}^3).
\end{align*}
Substituting $\sigma_\Delta = \sqrt{2}\sigma_{\mathrm{eff}}$ gives $\overline{\KL}_{\mathrm{ABCD}} = \frac{1}{4}\overline{G}(M)\sigma_\Delta^2 + O(\sigma_\Delta^3)$.
For a flip between top-2 classes, $\xi = \delta z_{(2)}-\delta z_{(1)} = \sigma_\Delta U > \Delta$. By (A2)--(A3), changing variables $u = d/\sigma_\Delta$ yields
\begin{align*}
F_{\mathrm{pred}} &= \int_0^\infty p_\Delta(d)\,P(U > d/\sigma_\Delta)\,dd + O(\sigma_\Delta^2) \\
&= \sigma_\Delta\,p_\Delta(0^+)\,\E[U_+] + o(\sigma_\Delta),
\end{align*}
using $\int_0^\infty P(U>u)\,du = \E[U_+]$ (and symmetry for $U$). Conditioning on $y\in\{y_{(1)},y_{(2)}\}$ multiplies by $\rho_{\mathrm{tie}}(M)$, and substituting $\sigma_\Delta = 2\sqrt{\overline{\KL}/\overline{G}(M)}$ yields Eq.~\eqref{eq:flip_law} (and Eq.~\eqref{eq:kappa_gauss} for $U\sim\mathcal{N}(0,1)$ since $\E[U_+]=1/\sqrt{2\pi}$). Finally, letting $\delta_y(d)=P(y{=}y_{(1)}\mid d)-P(y{=}y_{(2)}\mid d)$, net accuracy drift is
\[
|\Delta\mathrm{Acc}| = \left|\int_0^\infty p_\Delta(d)\,\delta_y(d)\,P(U>d/\sigma_\Delta)\,dd\right| + O(\sigma_\Delta^2).
\]
Under (A4), $|\delta_y(d)|\le L_y d$, so the integral is $O\!\left(\sigma_\Delta^2\int_0^\infty u P(U>u)\,du\right) = O(\sigma_\Delta^2) = O(\overline{\KL}_{\mathrm{ABCD}})$.
\end{proof}

\begin{remark}[Sharpness of Assumptions (A2) and (A4)]
\label{rem:assumptions}
Both extra conditions are mathematically necessary. First, isotropy alone does not fix $\sqrt{2/\pi}$: scaling an isotropic perturbation by an independent radial mixture $R\in\{0,\sqrt{2}\}$ (probability $1/2$ each) preserves $\E[R^2]{=}1$ and second-order $\overline{\KL}$ while reducing $\E[U_+]$ and $F_{\mathrm{corr}}$ by $1/\sqrt{2}$. Second, mere continuity $P(y{=}y_{(1)}\mid 0^+){=}P(y{=}y_{(2)}\mid 0^+)$ does not imply $|\Delta\mathrm{Acc}|{=}O(\overline{\KL})$: if $P(y{=}y_{(1)}\mid d){=}\frac{1+\sqrt{d}}{2}$, net accuracy loss scales as $\int_0^1 \sqrt{d}\,\Phi(-d/\sigma)\,dd = \Theta(\sigma^{3/2}) = \Theta(\overline{\KL}^{3/4})$; Lipschitz balance $O(d)$ is required for $O(\sigma^2)=O(\overline{\KL})$. Finally, at tiny $\sigma_\Delta$, trained classifiers can exhibit local margin repulsion ($p_\Delta(\sigma_\Delta) < p_\Delta(0.08)$), making $p_\Delta(\sigma_\Delta)$ the exact local density scale (\S\ref{sec:exp_nn}).
\end{remark}

\subsection{Fisher Curvature Water-Filling and the Master Law}
Let layer $\ell\in\{1,\dots,L\}$ have $n_\ell$ weights ($N{=}\sum_\ell n_\ell$) quantized to bit-width $b_\ell$ with zero-mean independent quantization noise variance $\mathrm{Var}(\Delta W_{\ell,ij}) = C_{\mathrm{fmt}}\,\sigma_{0,\ell,ij}^2\,2^{-2b_\ell}$, where $C_{\mathrm{fmt}}$ captures format efficiency (\texttt{INT4} vs.\ \texttt{FP4}, $H_{128}$ rotation, hole-free bijection). By second-order expansion with diagonal Fisher information $\mathcal{F}_\ell = \E_{x,y\sim P_0}[(\nabla_{W_\ell}\log P_0(y|x))^2]$, defining layer susceptibility $\lambda_\ell \equiv \frac{1}{2}\sum_{ij}\mathcal{F}_{\ell,ij}\sigma_{0,\ell,ij}^2$:
\begin{equation}
\label{eq:fisher_kl}
\overline{\KL}(M;\{b_\ell\}) \approx C_{\mathrm{fmt}}\sum_{\ell=1}^L \lambda_\ell\,2^{-2b_\ell} + \overline{\KL}_{\mathrm{compute}}.
\end{equation}

\begin{theorem}[Three-Term Master Law \& KKT Water-Filling]
\label{thm:master}
Assume Mode~1 accumulation guarantees $\overline{\KL}_{\mathrm{compute}}\equiv 0$ and Theorem~\ref{thm:flip_law} holds. Minimizing $\bar{b}=\frac{1}{N}\sum_\ell n_\ell b_\ell$ subject to $F_{\mathrm{corr}}\le\epsilon$ yields unique KKT water-filling bit allocation
\begin{equation}
\label{eq:waterfill}
b_\ell^* = \bar{b}^* + \tfrac{1}{2}\log_2\!\left(\frac{\lambda_\ell/n_\ell}{\widetilde{\lambda}(M)}\right),\;
\widetilde{\lambda}(M) \equiv \Big(\prod_{\ell=1}^L (\lambda_\ell/n_\ell)^{n_\ell}\Big)^{1/N},
\end{equation}
and the minimum achievable average bit-width
\begin{equation}
\label{eq:master_law}
\begin{aligned}
\bar{b}^*(M,\epsilon) &= \tfrac{1}{2}\log_2 C_{\mathrm{fmt}} + \tfrac{1}{2}\log_2\!\big(N\widetilde{\lambda}(M)\big) \\
&\quad + \log_2\!\left(\frac{\kappa_{\mathrm{corr}}(M)}{\epsilon}\right).
\end{aligned}
\end{equation}
Relative to uniform bit-width (governed by arithmetic mean $\bar{\lambda}=\frac{1}{N}\sum_\ell\lambda_\ell$), water-filling saves exactly the Jensen gap
\begin{equation}
\label{eq:jensen}
\Delta b_{\mathrm{alloc}} = \frac{1}{2}\log_2\!\left(\frac{\bar{\lambda}(M)}{\widetilde{\lambda}(M)}\right) \ge 0.
\end{equation}
\end{theorem}
\begin{proof}
Under $\overline{\KL}_{\mathrm{compute}}\equiv 0$, constraint $F_{\mathrm{corr}}\le\epsilon$ becomes $\sum_\ell \lambda_\ell 2^{-2b_\ell} \le \epsilon^2/(C_{\mathrm{fmt}}\kappa_{\mathrm{corr}}^2)$ via Theorem~\ref{thm:flip_law}. Forming the Lagrangian $\mathcal{L}(\{b_\ell\},\nu)=\frac{1}{N}\sum_\ell n_\ell b_\ell + \nu\big(\sum_\ell \lambda_\ell 2^{-2b_\ell} - \frac{\epsilon^2}{C_{\mathrm{fmt}}\kappa_{\mathrm{corr}}^2}\big)$ and setting $\partial\mathcal{L}/\partial b_\ell = 0$ gives
\[
2^{-2b_\ell^*} = \frac{n_\ell}{2\ln 2\cdot N\nu\,\lambda_\ell}.
\]
Thus every parameter contributes equal KL distortion $\frac{\lambda_\ell}{n_\ell}2^{-2b_\ell^*} = \text{const} = \frac{\epsilon^2}{N C_{\mathrm{fmt}}\kappa_{\mathrm{corr}}^2}$. Taking $-\frac{1}{2}\log_2(\cdot)$ gives $b_\ell^* = \frac{1}{2}\log_2(N C_{\mathrm{fmt}}\frac{\lambda_\ell}{n_\ell}) + \log_2(\kappa_{\mathrm{corr}}/\epsilon)$. Averaging with weights $n_\ell/N$ produces Eq.~\eqref{eq:master_law} and Eq.~\eqref{eq:waterfill}. For uniform $b_\ell\equiv b_{\mathrm{unif}}$, the constraint requires $N\bar{\lambda}2^{-2b_{\mathrm{unif}}} = \epsilon^2/(C_{\mathrm{fmt}}\kappa_{\mathrm{corr}}^2)$; subtracting Eq.~\eqref{eq:master_law} yields Eq.~\eqref{eq:jensen}, which is non-negative by AM--GM.
\end{proof}

\begin{corollary}[Threshold Ordering \& McNemar Caution]
\label{cor:ordering}
Because $|\Delta\mathrm{Acc}| = |p_{01}-p_{10}| \le p_{10}+p_{01} = F_{\mathrm{corr}}$, for any common tolerance $\epsilon$, $b^*_{\mathrm{acc}}(M,\epsilon)\le b^*_{\mathrm{flip}}(M,\epsilon)$ holds unconditionally. However, $b^*_{\mathrm{McNemar}}(\alpha)\le b^*_{\mathrm{flip}}(\epsilon)$ does \emph{not} hold unconditionally: e.g., at $N{=}14{,}042,\epsilon{=}0.005,\alpha{=}0.05$, having $n_{10}{=}10,n_{01}{=}0$ passes flips ($F_{\mathrm{corr}}{=}0.00071<\epsilon$) while exact two-sided McNemar rejects ($p{=}2/2^{10}{=}0.00195<\alpha$). Moreover, failing to reject McNemar ($p>0.05$) indicates no statistically detected difference, not formal statistical equivalence (which requires a pre-specified TOST margin $\delta$).
\end{corollary}

\begin{figure*}[t]
\centering
\includegraphics[width=\textwidth]{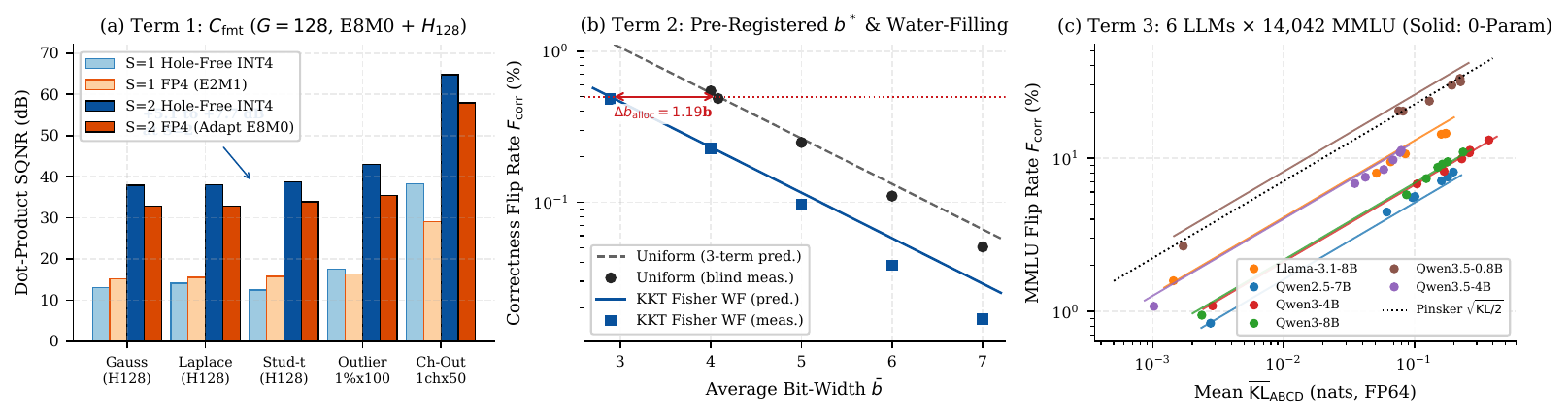}
\caption{\textbf{End-to-end verification of all three terms in Eq.~\eqref{eq:master_law}.} (a)~\textbf{Term~1 ($C_{\mathrm{fmt}}$):} Dot-product SQNR ($K{=}4096$, $G{=}128$, \texttt{E8M0}+$H_{128}$). \texttt{FP4\_E2M1} leads at $S{=}1$ on smooth distributions, whereas hole-free \texttt{INT4} dominates at $S{=}2$ by $+4.8\text{--}7.7\text{ dB}$ even against 2-slice \texttt{FP4} with an extra adaptive residual scale. (b)~\textbf{Term~2 ($\widetilde{\lambda}$):} Pre-registered predictions (lines) vs.\ blind measurements (markers) on an $N{=}80{,}000$ 12-layer network; KKT Fisher water-filling saves exactly $\Delta b_{\mathrm{alloc}}{=}1.19\text{ bits}$ at $F_{\mathrm{corr}}{=}0.50\%$. (c)~\textbf{Term~3 ($\kappa_{\mathrm{corr}}$):} Six real open LLMs $\times$ full 14,042-question MMLU ($674{,}016$ arm evals); solid lines are zero-free-parameter predictions from BF16 margin geometry alone.}
\label{fig:hero}
\end{figure*}

\section{Experiments}
\label{sec:exp}

We test every term of Eq.~\eqref{eq:master_law} independently and end-to-end, reporting both positive confirmations and negative boundaries.

\subsection{Term 1: $S{=}1$ vs.\ $S{=}2$ Arithmetic Format Head-to-Head}
\label{sec:exp_fmt}

We benchmark $256$ inner products of length $K{=}4096$ ($1{,}048{,}576$ elements, group size $G{=}128$) comparing (i)~our hole-free Radix-16 \texttt{INT4} ($[-8,7]{+}[0,15]$), (ii)~holey symmetric \texttt{INT4} ($[-7,7]{+}[-7,7]/16$, $225$ levels), (iii)~single-scale fixed-shift 2-slice \texttt{FP4\_E2M1} (\texttt{FP4/4}, equal scale bytes), and (iv)~adaptive-residual 2-slice \texttt{FP4\_E2M1} (\texttt{FP4Ad}, strongest possible 2-slice \texttt{FP4} given a second independent \texttt{E8M0} scale per group).

\begin{table}[t]
\centering
\caption{\textbf{Term 1 Head-to-Head ($K{=}4096$ Dot-Product SQNR in dB, $G{=}128$, \texttt{E8M0}).} Honest crossover: \texttt{FP4\_E2M1} leads at $S{=}1$ on smooth distributions, while hole-free \texttt{INT4} wins $10/10$ at $S{=}2$ (+4.8 to +9.4 dB over adaptive 2-slice \texttt{FP4}) and beats holey symmetric \texttt{INT4} by +1.1 to +2.3 dB.}
\label{tab:fmt_h2h}
\setlength{\tabcolsep}{3.1pt}
\scriptsize
\begin{tabular}{@{}l@{\;}crrrrr@{}}
\toprule
Distribution & Rot & \multicolumn{2}{c}{$S{=}1$ (4b)} & \multicolumn{3}{c}{$S{=}2$ (8b)} \\
\cmidrule(lr){3-4}\cmidrule(l){5-7}
 & & INT4 & FP4 & INT4 & Sym7 & FP4/4\;/\;FP4Ad \\
\midrule
Gaussian & Raw & 14.04 & \textbf{14.84} & \textbf{37.81} & 36.72 & 29.00\;/\;32.67 \\
Gaussian & $H_{128}$ & 13.08 & \textbf{15.27} & \textbf{37.94} & 36.02 & 29.50\;/\;32.82 \\
Laplace & Raw & 9.31 & \textbf{13.88} & \textbf{35.09} & 32.82 & 26.36\;/\;31.19 \\
Laplace & $H_{128}$ & 14.10 & \textbf{15.56} & \textbf{37.96} & 37.08 & 29.32\;/\;32.89 \\
Student-$t$ (3) & Raw & 7.74 & \textbf{10.69} & \textbf{30.78} & 29.55 & 22.21\;/\;27.26 \\
Student-$t$ (3) & $H_{128}$ & 12.47 & \textbf{15.79} & \textbf{38.66} & 36.81 & 29.88\;/\;33.88 \\
Outlier 1\%$\times$100 & Raw & \textbf{16.48} & 16.46 & \textbf{25.85} & 25.80 & 20.58\;/\;25.25 \\
Outlier 1\%$\times$100 & $H_{128}$ & \textbf{17.61} & 16.38 & \textbf{43.03} & 41.10 & 33.56\;/\;35.37 \\
Ch-Out 1ch$\times$50 & Raw & \textbf{22.34} & 17.52 & \textbf{47.36} & 45.47 & 37.23\;/\;37.95 \\
Ch-Out 1ch$\times$50 & $H_{128}$ & \textbf{38.26} & 29.10 & \textbf{64.73} & 63.11 & 55.05\;/\;57.94 \\
\bottomrule
\end{tabular}
\end{table}

Table~\ref{tab:fmt_h2h} and Fig.~\ref{fig:hero}(a) expose a sharp format crossover:
\begin{itemize}
\item \textbf{Single-slice ($S{=}1$) honesty:} On Gaussian, Laplace, and Student-$t$ distributions (even after $H_{128}$), \texttt{FP4\_E2M1} leads uniform \texttt{INT4} by $0.8\text{--}3.3\text{ dB}$ because its denser spacing near zero matches $G{=}128$ Gaussian tails. Conversely, on $H_{128}$-rotated LLM channel outliers (which spread into flat-topped $\pm c$ distributions), \texttt{INT4} leads \texttt{FP4} by $+9.16\text{ dB}$ ($38.26$ vs.\ $29.10\text{ dB}$) because \texttt{FP4} leaves a wide $[4,6]$ gap.
\item \textbf{Two-slice ($S{=}2$) dominance:} Once layers enter $S{=}2$, hole-free \texttt{INT4} wins $10/10$ configurations: $+8.4\text{--}10.1\text{ dB}$ ($>1.4\text{ bits}$) over single-scale \texttt{FP4/4}, $+4.8\text{--}9.4\text{ dB}$ over adaptive \texttt{FP4Ad} ($+5.3\text{--}12.3\text{ dB}$ under FP32 scales with $H_{128}$), and $+1.1\text{--}3.1\text{ dB}$ over holey symmetric \texttt{Sym7}.
\item \textbf{Orthogonal product law, \texttt{E8M0} tax, and $+0.5$ truncation offset:} On $(S_x,S_y)\in\{1,2,3\}^2$, measured product relative RMSE matches $\sqrt{\epsilon_x^2+\epsilon_y^2}$ to $3$ significant digits (e.g., $(1,1)$: $22.28\%$ vs.\ $22.27\%$; $(2,2)$: $1.292\%$ vs.\ $1.293\%$). Table~\ref{tab:trunc_e8m0} shows that \texttt{E8M0} costs only $1.24\text{ dB}$ ($S{=}1$) / $2.29\text{ dB}$ ($S{=}2$) vs.\ \texttt{E5M3} at $G{=}128$ while eliminating scale multipliers, and adding the $+0.5s$ midpoint offset during $O(1)$ Plane-1 drop recovers $+20.9\text{ dB}$ ($2.65\to 23.58\text{ dB}$).
\end{itemize}

\begin{table}[t]
\centering
\caption{\textbf{Scale Tax (\texttt{E8M0} vs.\ \texttt{E5M3}, $G{=}128$) and $O(1)$ Truncation Midpoint-Offset Ablation ($K{=}8192$).}}
\label{tab:trunc_e8m0}
\setlength{\tabcolsep}{3.0pt}
\scriptsize
\begin{tabular}{@{}lrrrr@{}}
\toprule
Scale / Trunc. & $S{=}1$ & $S{=}2$ & Raw Drop & $+0.5s$ Drop \\
\midrule
\texttt{E8M0} ($4.06\text{b}$) & $13.18\text{ dB}$ & $37.86\text{ dB}$ & $2.65\text{ dB}$ & $\mathbf{23.58\text{ dB}}$ \\
\texttt{E5M3} ($4.06\text{b}$) & $14.42\text{ dB}$ & $40.16\text{ dB}$ & ($12.7\%$ err) & ($\mathbf{3.21\%}$ err) \\
\bottomrule
\end{tabular}
\end{table}

\subsection{Term 2: Pre-Registered Prediction \& Blind Test}
\label{sec:exp_nn}

To test the entire three-term chain~\eqref{eq:master_law} without any fitted parameter, we train a 12-layer heterogeneous ResMLP ($N{=}49{,}152$ block weights, layer Fisher ratio $224.7\times$, held-out $N_{\mathrm{test}}{=}80{,}000$, $\mathrm{Acc}_0{=}81.82\%$). \emph{Before executing any quantization}, we compute exact diagonal Fisher $\lambda_\ell$ via \texttt{torch.func.vmap} and BF16 margin geometry ($\overline{G}{=}0.11675$, $p_\Delta(0^+){=}0.11516$ at $\mathrm{bw}{=}0.08$, $\rho_{\mathrm{tie}}{=}0.89688$, $\kappa_{\mathrm{corr}}{=}0.24118$), locking exact predictions for target $\epsilon{=}0.5000\%$:
\[
\bar{b}^*_{\mathrm{unif}} = 4.081\text{ b},\quad
\bar{b}^*_{\mathrm{WF}} = 2.888\text{ b},\quad
\Delta b_{\mathrm{alloc}} = 1.193\text{ b}.
\]

\begin{table}[t]
\centering
\caption{\textbf{Pre-Registered Blind Verification ($N_{\mathrm{test}}{=}80{,}000$, 10 seeds).} Zero fitted parameters; starred rows plug pre-registered $\bar{b}^*(0.500\%)$ directly into blind evaluation.}
\label{tab:prereg}
\setlength{\tabcolsep}{2.4pt}
\scriptsize
\begin{tabular}{@{}lrrrrrr@{}}
\toprule
Scheme ($\bar{b}$) & Pred KL & Meas KL & Err & Pred Fl. & Meas Fl. & Err \\
\midrule
Unif $4.08^*$ & $4.30\text{e-}4$ & $4.55\text{e-}4$ & $+5.9\%$ & $\mathbf{0.500\%}$ & $\mathbf{0.486\%}$ & $\mathbf{-2.8\%}$ \\
WF $2.89^*$ & $4.30\text{e-}4$ & $4.51\text{e-}4$ & $+5.0\%$ & $\mathbf{0.500\%}$ & $\mathbf{0.483\%}$ & $\mathbf{-3.4\%}$ \\
\midrule
Unif $5.00$ & $1.20\text{e-}4$ & $1.21\text{e-}4$ & $+0.7\%$ & $0.264\%$ & $0.249\%$ & $-6.0\%$ \\
Unif $6.00$ & $3.01\text{e-}5$ & $2.93\text{e-}5$ & $-2.4\%$ & $0.132\%$ & $0.110\%$ & $-16.9\%$ \\
WF $4.00$ & $9.20\text{e-}5$ & $1.02\text{e-}4$ & $+10.5\%$ & $0.231\%$ & $0.228\%$ & $-1.5\%$ \\
\midrule
\multicolumn{7}{@{}p{0.96\columnwidth}@{}}{\emph{Discrete $S{\in}\{1,2\}$ ($\bar{b}{=}5.33\text{b}$, 4/12 $T_2$):} Fisher WF KL $4.42\text{e-}5$ vs.\ $E_{\mathrm{top}}^{\mathrm{act}}$ $3.16\text{e-}4$ ($7.1\times$ lower). \emph{$S{=}2$ format transfer:} \texttt{Sym7} pred $1.25\times$ / meas $1.18\times$ flips; \texttt{FP4/4} pred $2.91\times$ / meas $4.65\times$ flips ($11.95\times$ KL).} \\
\bottomrule
\end{tabular}
\end{table}

Table~\ref{tab:prereg} and Fig.~\ref{fig:hero}(b) confirm all three links simultaneously:
\begin{itemize}
\item \textbf{Critical bit-width precision:} Plugging the pre-registered $4.081\text{ b}$ (Uniform) and $2.888\text{ b}$ (KKT-WF) produces $0.486\%$ and $0.483\%$ flips ($-2.8\%/-3.4\%$ vs.\ $0.500\%$) and nearly identical KL ($4.55\text{e-}4$ vs.\ $4.51\text{e-}4$, $0.8\%$ apart) while saving $1.193\text{ bits/param}$.
\item \textbf{Why Fisher beats activation energy ($E_{\mathrm{top}}^{\mathrm{act}}$):} Upgrading 4/12 layers to $T_2$ ($\bar{b}{=}5.33\text{ b}$) using Fisher selects sensitive boundary layers $\{0,1,10,11\}$ and cuts KL by $7.1\times$ ($4.42\text{e-}5$ vs.\ $3.16\text{e-}4$) compared to activation-energy selection $\{8,9,10,11\}$, directly explaining why our earlier $E_{\mathrm{top}}^{\mathrm{act}}$ heuristic was falsified on LLMs.
\item \textbf{Local margin repulsion at $b{=}7.0$:} At tiny $\sigma_\Delta{\approx}0.007$ ($b{=}7.0$), KKT-WF KL remains accurate ($+6.8\%$), while measured flips ($0.0169\%$, $13$ items) fall $41.6\%$ below the fixed-$\mathrm{bw}{=}0.08$ prediction. Direct margin profiling resolves this quantitatively: local density drops from $0.1152$ at $\mathrm{bw}{=}0.08$ to $0.0650$ at $\mathrm{bw}{=}0.005$ ($-43.6\%$), matching the $-41.6\%$ offset and confirming that local $p_\Delta(\sigma_\Delta)$ governs ultra-high precision.
\end{itemize}

\subsection{Term 3: 674,016 Full-MMLU \& 2,638 GSM8K Evaluations}
\label{sec:exp_llm}

We evaluate 6 open LLMs across all $14{,}042$ test questions of MMLU (57 subjects) over 7 mixed $T_1/T_2$ layer fractions $\rho\in\{0.0,0.10,0.20,0.35,0.50,0.70,1.00\}$ ($6{\times}7{\times}14{,}042 = 589{,}764$ quantized + $6{\times}14{,}042 = 84{,}252$ BF16 baseline $= 674{,}016$ total arm evaluations), plus paired full-dataset GSM8K ($1{,}319$ items $\times 2$ models $= 2{,}638$ paired items, $10{,}552$ arm evals) on NVIDIA H20 GPUs using \texttt{FP64} KL.

\begin{table*}[t]
\centering
\caption{\textbf{Full 14,042-Question MMLU Results Across 6 Open LLMs (674,016 Total Arm Evaluations).} Across all 6 models, within-model flips strictly follow $\overline{\KL}_{\mathrm{ABCD}}^{1/2}$ ($R^2_{\log}{=}0.9971\text{--}0.9997$, mean exponent $0.5105\pm 0.0251$), and zero-free-parameter $\kappa_{\mathrm{corr}}^{\mathrm{th}}$ predicts measured $\kappa_{\mathrm{corr}}^{\mathrm{emp}}$ to $1.1\%\text{--}8.6\%$ on sharp models ($R^2_{0\text{p}}{=}0.937\text{--}0.995$). Single-slice $T_1$ ($\rho{=}0$) significantly degrades accuracy on all 6 models, whereas $T_2$ ($\rho{=}1$) removes detectable McNemar difference ($p>0.05$).}
\label{tab:mmlu6}
\setlength{\tabcolsep}{3.3pt}
\scriptsize
\begin{tabular}{@{}lrrrrrrrrrrr@{}}
\toprule
Model & BF16 Acc & $\overline{G}$ & $p_\Delta(0^+)$ & $\kappa_{\mathrm{corr}}^{\mathrm{th}}$ & $\kappa_{\mathrm{corr}}^{\mathrm{emp}}$ & Exp.\ $\alpha$ & $R^2_{\log}$ & $R^2_{0\text{p}}$ & $\Delta\mathrm{Acc}(T_1)$ & $\Delta\mathrm{Acc}(T_2)$ [95\% CI] & $p_{\mathrm{McN}}(T_2)$ \\
\midrule
Qwen3-4B-Instruct & 70.50\% & 0.1418 & 0.1453 & 0.2109 & 0.2087 & 0.5079 & 0.9990 & \textbf{0.9949} & $-5.09\text{ pp}$ & $-0.18\text{ pp}$ [$-0.35,+0.00$] & 0.052 \\
Qwen3-8B & 72.86\% & 0.1452 & 0.1468 & 0.2170 & 0.2139 & 0.5307 & 0.9971 & \textbf{0.9861} & $-2.56\text{ pp}$ & $-0.05\text{ pp}$ [$-0.21,+0.11$] & 0.603 \\
Qwen3.5-4B & 74.41\% & 0.3214 & 0.3900 & 0.4019 & 0.3681 & 0.5257 & 0.9976 & \textbf{0.9503} & $-3.06\text{ pp}$ & $-0.14\text{ pp}$ [$-0.31,+0.04$] & 0.123 \\
Qwen2.5-7B-Instruct & 71.79\% & 0.1006 & 0.0939 & 0.1616 & 0.1756 & 0.5265 & 0.9997 & \textbf{0.9373} & $-0.86\text{ pp}$ & $+0.10\text{ pp}$ [$-0.06,+0.25$] & 0.231 \\
Llama-3.1-8B-Instruct & 68.64\% & 0.3407 & 0.4293 & 0.4107 & 0.3650 & 0.4631 & 0.9994 & 0.8236 & $-5.18\text{ pp}$ & $+0.01\text{ pp}$ [$-0.21,+0.21$] & 1.000 \\
Qwen3.5-0.8B & 48.25\% & 0.5958 & 1.2609 & 0.8155 & 0.6823 & 0.5091 & 0.9973 & 0.7323 & $-6.72\text{ pp}$ & $-0.14\text{ pp}$ [$-0.42,+0.13$] & 0.353 \\
\bottomrule
\end{tabular}
\end{table*}

Table~\ref{tab:mmlu6} and Fig.~\ref{fig:hero}(c) show three decisive empirical confirmations:
\begin{enumerate}
\item \textbf{Universal $\overline{\KL}^{1/2}$ law and zero-parameter slope:} All 6 models exhibit near-exact half-power scaling ($R^2_{\log}{=}0.9971\text{--}0.9997$, mean exponent $0.5105\pm 0.0251$). On the 4 sharpest models, Eq.~\eqref{eq:kappa_gauss} predicts per-sample flips with zero fitted parameters at $R^2{=}0.937\text{--}0.995$ (e.g., Qwen3-4B: $\kappa_{\mathrm{corr}}^{\mathrm{th}}{=}0.2109$ vs.\ measured $0.2087$, error $1.1\%$). On the broader-margin Qwen3.5-0.8B ($\overline{G}{=}0.596$), multi-way ties slightly attenuate the two-way prefactor ($0.682$ vs.\ $0.816$).
\item \textbf{Exact $2^{-2\Delta b}$ KL and $2^{-\Delta b}$ Flip scaling on real LLMs:} Table~\ref{tab:t1t2_scale} reports the fixed $T_1\to T_2$ endpoints across all 6 models. Geometric-mean $\overline{\KL}_{\mathrm{ABCD}}$ drops by $\mathbf{76.9\times}$ (implied $\Delta b{=}\frac{1}{2}\log_2 76.9{=}3.13\text{ bits}$, matching actual effective $\Delta b{=}2.69\text{--}3.39\text{ bits}$ on the 4B--8B models), while geometric-mean flip rate drops by $\mathbf{8.77\times}$---matching $\sqrt{76.9}{=}8.77\times$ to two decimal places.
\item \textbf{Single-slice $T_1$ is not lossless; GSM8K confirms generative transfer:} Single-slice $T_1$ degrades full MMLU by $-0.86\text{ to }-6.72\text{ pp}$ ($-1.12\text{ to }-6.20\text{ pp}$ on fixed-head $T_1$, $p\le 2.3\times 10^{-6}$). On full 1,319-question GSM8K (Table~\ref{tab:gsm8k}, Fig.~\ref{fig:sys}(b)), $T_1$ drops Qwen2.5-7B by $-1.90\text{ pp}$ ($p{=}0.021$, exact-token match $0.0\%$) and Qwen3-4B by $-1.74\text{ pp}$ ($p{=}0.038$, exact-token match $0.0\%$); upgrading to $\rho{=}0.35$ or $T_2$ restores $p>0.24$, raises retention to $98.0\%\text{--}98.2\%$, and increases full-trace exact-token match across $\sim 300$-token chains to $27.9\%\text{--}34.1\%$ (median first divergence pushed from token $8\text{--}10$ to token $51\text{--}78$).
\item \textbf{End-to-end exact diagonal Fisher water-filling on all 6 real LLMs (Table~\ref{tab:fisher6}):} Computing exact per-sample 4-class ABCD diagonal Fisher on $N_{\mathrm{cal}}{=}128$ stratified prompts (disjoint from $13{,}914$ strictly held-out MMLU questions) and promoting layers in KKT marginal order ($\Delta\KL_\ell/n_\ell$) decisively validates Term~2 at 0.8B--8B scale: (i)~layer $\Delta\KL_\ell/n_\ell$ spans $2{,}202\times\text{--}5{,}295\times$ (automatically surfacing compact GQA \texttt{v\_proj}/\texttt{k\_proj} and hybrid \texttt{linear\_attn} projections), yielding real-LLM Jensen gains $\Delta b_{\mathrm{alloc}}{=}0.44\text{--}1.12\text{ bits}$; (ii)~zero-parameter end-to-end held-out flip prediction jumps from negative under $E_{\mathrm{top}}^{\mathrm{act}}$ ($-1.20\text{ to }+0.41$) to $R^2_{\mathrm{e2e}}{=}0.986\text{--}0.9975$ on 4/6 models ($0.849$ on 0.8B; on Qwen3-8B, large-$T_1$ non-linearity yields raw $R^2{=}0.681$ while shape $R^2{=}0.964$); and (iii)~at $\rho{=}0.70$, Fisher cuts KL by $4.7\times\text{--}22.0\times$ while using $0.23\text{--}1.00$ \emph{fewer} bits than $E_{\mathrm{top}}^{\mathrm{act}}$, achieving non-significant McNemar $\Delta\mathrm{Acc}$ already at $5.93\text{ b}$ (Qwen2.5-7B, $p{=}0.566$), $6.33\text{ b}$ (Qwen3-8B, $p{=}0.242$), and $7.00\text{ b}$ (Qwen3.5-4B, $p{=}0.106$).
\end{enumerate}

\begin{table}[t]
\centering
\caption{\textbf{6-LLM Exact Diagonal Fisher Water-Filling vs.\ $E_{\mathrm{top}}^{\mathrm{act}}$ on Full 14,042 MMLU (H20).} $R^2_{\mathrm{held}}$ is zero-parameter e2e flip prediction on $13{,}914$ strictly held-out questions; KL gain is $\KL_{\mathrm{act}}/\KL_{\mathrm{Fisher}}$ at $\rho{=}0.70$ (where Fisher also uses $0.23\text{--}1.00$ fewer bits).}
\label{tab:fisher6}
\setlength{\tabcolsep}{2.2pt}
\scriptsize
\begin{tabular}{@{}lrrrrrr@{}}
\toprule
Model & $\Delta b_{\mathrm{alloc}}$ & $R^2_{\mathrm{act}}$ & $R^2_{\mathrm{held}}$ & $\frac{\KL_{\mathrm{act}}}{\KL_{\mathrm{Fish}}}$ & Fl.$_{\mathrm{act}}$ & Fl.$_{\mathrm{Fish}}$ \\
\midrule
Qwen3-4B & 0.86b & $-0.42$ & \textbf{0.9975} & $7.87\times$ & 6.78\% & \textbf{2.44\%} \\
Llama-3.1-8B & 1.12b & $+0.41$ & \textbf{0.9938} & \textbf{21.96$\times$} & 7.98\% & \textbf{1.90\%} \\
Qwen2.5-7B & 0.58b & $-1.20$ & \textbf{0.9873} & $4.74\times$ & 4.45\% & \textbf{1.86\%} \\
Qwen3.5-4B & 0.60b & $-0.15$ & \textbf{0.9862} & $10.11\times$ & 6.83\% & \textbf{1.71\%} \\
Qwen3.5-0.8B & 0.44b & $-0.20$ & \textbf{0.8489} & $8.69\times$ & 20.33\% & \textbf{5.36\%} \\
Qwen3-8B & 1.09b & $-0.79$ & 0.6807$^\dagger$ & $9.39\times$ & 5.77\% & \textbf{1.99\%} \\
\bottomrule
\multicolumn{7}{@{}p{0.96\columnwidth}@{}}{\tiny $^\dagger$Qwen3-8B large-$T_1$ Taylor overshoot gives raw $R^2{=}0.681$, endpoint shape $R^2{=}0.964$; $p{=}0.242$ at $6.33\text{b}$.}
\end{tabular}
\end{table}

\begin{table}[t]
\centering
\caption{\textbf{Fixed-Endpoint $T_1{\to}T_2$ Scaling on 6 Real LLMs (14,042 MMLU).} Geometric-mean flip drop ($8.77\times$) equals $\sqrt{76.9\times}$ to two decimal places, confirming $F_{\mathrm{corr}}\propto \overline{\KL}^{1/2}\propto 2^{-\Delta b}$.}
\label{tab:t1t2_scale}
\setlength{\tabcolsep}{2.5pt}
\scriptsize
\begin{tabular}{@{}lrrrrrr@{}}
\toprule
Model & $\KL(T_1)$ & $\KL(T_2)$ & Ratio & Fl.($T_1$) & Fl.($T_2$) & Ratio \\
\midrule
Llama-3.1-8B & 0.1820 & 0.00220 & $82.5\times$ & 14.66\% & 1.89\% & $7.74\times$ \\
Qwen2.5-7B & 0.2090 & 0.00343 & $61.0\times$ & 7.80\% & 1.02\% & $7.66\times$ \\
Qwen3-4B & 0.3517 & 0.00375 & $93.8\times$ & 12.92\% & 1.21\% & $10.67\times$ \\
Qwen3-8B & 0.2374 & 0.00316 & $75.2\times$ & 10.92\% & 1.12\% & $9.77\times$ \\
Qwen3.5-0.8B & 0.1987 & 0.00198 & $100.6\times$ & 30.02\% & 3.01\% & $9.99\times$ \\
Qwen3.5-4B & 0.0707 & 0.00122 & $58.0\times$ & 9.86\% & 1.34\% & $7.36\times$ \\
\midrule
\textbf{Geom.\ Mean} & --- & --- & $\mathbf{76.9\times}$ & --- & --- & $\mathbf{8.77\times}$ \\
\bottomrule
\end{tabular}
\end{table}

\begin{table}[t]
\centering
\caption{\textbf{Full Paired GSM8K ($1{,}319{\times}2$ Items, Max 512 Tokens).} BF16 baselines: Qwen2.5-7B $90.98\%$, Qwen3-4B $88.93\%$. ``ExTok'' is full-trace exact token match; ``Div'' is median first-divergence token.}
\label{tab:gsm8k}
\setlength{\tabcolsep}{2.2pt}
\scriptsize
\begin{tabular}{@{}llrrrrrr@{}}
\toprule
Model & Arm ($\rho$) & Acc & $\Delta$pp & $p_{\mathrm{McN}}$ & Flips & ExTok & Div \\
\midrule
Qwen2.5 & $T_1$ ($0.00$) & 89.08\% & $-1.90$ & \textbf{0.021} & 8.26\% & 0.0\% & 8 \\
\;\;-7B & Mix ($0.35$) & 90.22\% & $-0.76$ & 0.358 & 7.28\% & 0.8\% & 10 \\
 & $T_2$ ($1.00$) & 90.37\% & $-0.61$ & 0.243 & 2.73\% & \textbf{34.1\%} & \textbf{51} \\
\midrule
Qwen3 & $T_1$ ($0.00$) & 87.19\% & $-1.74$ & \textbf{0.038} & 8.57\% & 0.0\% & 10 \\
\;\;-4B & Mix ($0.35$) & 88.10\% & $-0.83$ & 0.329 & 7.96\% & 0.0\% & 11 \\
 & $T_2$ ($1.00$) & 89.16\% & $+0.23$ & 0.780 & 3.87\% & \textbf{27.9\%} & \textbf{78} \\
\bottomrule
\end{tabular}
\end{table}

\subsection{7nm System Energy Breakeven and Hardware Context}
\label{sec:exp_energy}

A valid hardware critique asks: under an arithmetic MAC energy model $c_0 + c_m w^2$, composing one 8-bit MAC from four 4-bit MACs costs $4c_0 + 64c_m$ versus $c_0 + 64c_m$ for native 8-bit---indeed, our own 7nm gate-level synthesis measures $61.53\text{ fJ}$ for AllINT4 $T_2$ versus $60.60\text{ fJ}$ for native \texttt{INT8} ($+0.93\text{ fJ}$ penalty).

\begin{figure*}[t]
\centering
\includegraphics[width=0.90\textwidth]{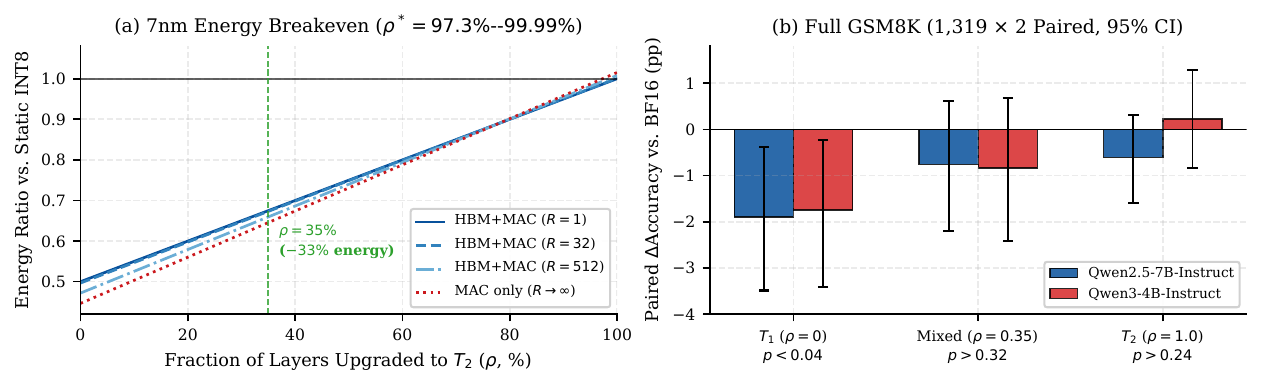}
\caption{\textbf{(a)~7nm system energy ratio} of mixed $T_1/T_2$ vs.\ static \texttt{INT8} across batch reuse $R$: breakeven $\rho^* \in [97.3\%, 99.99\%]$ yields $\sim 33\%$ net saving at $\rho{=}35\%$. \textbf{(b)~Full GSM8K ($1{,}319{\times}2$ paired):} $T_1$ degrades accuracy ($p{<}0.04$), while mixed $\rho{=}0.35$ and $T_2$ remove detectable drop ($p{>}0.24$).}
\label{fig:sys}
\end{figure*}

However, Theorem~\ref{thm:master} explains why evaluating $T_2$ at $\rho{=}100\%$ misses the system optimum. Under Fisher water-filling, only a fraction $\rho$ of layers need $T_2$ while $(1-\rho)$ run at $T_1$ ($27.05\text{ fJ}$ conservative MAC energy, half the weight traffic). Comparing mixed $T_1/T_2$ against static \texttt{INT8} with HBM3e weight fetch ($E_{\mathrm{bit}}{=}3{,}500\text{ fJ/bit}$) and weight reuse $R$ (batch size):
\begin{equation}
\rho^*(R) = \frac{E_{\mathrm{INT8}}(R) - E_{T_1}(R)}{E_{T_2}(R) - E_{T_1}(R)}.
\end{equation}
As Fig.~\ref{fig:sys}(a) shows, even on \textbf{pure arithmetic alone} ($R\to\infty$), $\rho^* = (60.60-27.05)/(61.53-27.05) = \mathbf{97.3\%}$. Including HBM3e fetches gives $\rho^* = 98.5\%\text{--}99.99\%$ for $R\in[1,512]$, delivering $\mathbf{32.5\%\text{--}34.1\%}$ net system energy reduction at $\rho{=}35\%$ ($\bar{b}{\approx}5.4\text{ b}$). Against a \emph{heterogeneous} chip integrating \emph{both} native \texttt{INT4} and native \texttt{INT8} multipliers, heterogeneous silicon does save $8.3\%$ arithmetic energy on $T_2$ layers, at the cost of dual multiplier area and losing single-layout columnar $O(1)$ precision scaling.

\subsection{Systems \& Silicon Manifestation (Verified Ledger)}
\label{sec:exp_sys}

While this paper focuses on the three-term mathematical kernel, the companion open-source kit validates the physical consequences of Eq.~\eqref{eq:master_law} across four hardware layers:
\begin{itemize}
\item \textbf{Deterministic Accumulation (\texttt{Q32}, Mode~1):} Bit-exact associative accumulation achieves $0$-byte divergence across batch sizes, $\text{TP}\in\{1,2,4,8\}$, and CPU/GPU replay, backed by $19/19$ Verilog RTL modules and $29/29$ Yosys SAT formal equivalence proofs.
\item \textbf{Memory-Bandwidth Decode Speedup (Mode~2):} Single-layout columnar \texttt{INT4}+\texttt{E8M0} unpack kernels sustain $1{,}658\text{ GB/s}$ on domestic AI accelerators ($1.42\times\text{--}2.07\times$ end-to-end decode speedup vs.\ BF16; $1.40\times\text{--}1.96\times$ on NVIDIA H20), and save $699\text{ GB}$ of HBM at 125B parameters / 196K context on an 8-GPU node ($1.39\times$ decode speedup).
\item \textbf{Test Suite Integrity:} All $284/284$ unit tests and $216/216$ raw archived JSON artifacts across $15$ domains pass independent offline verification (\texttt{PyTorch 2.9.1}).
\end{itemize}

\section{Related Work and Limitations}
\label{sec:related}

Table~\ref{tab:related} positions our work against 2018--2026 systems and theory. Multi-limb \texttt{INT8} approaches (Ozaki/ozIMMU~\cite{ootomo2024ozimmu}, Canonifier~\cite{sonnino2026canonifier}, BitExact LLM~\cite{mao2026bitexact}) guarantee determinism but expand memory $1.5\times\text{--}3\times$. Determinism patches for floats (TBIK~\cite{zhang2026tbik}, CertiSum~\cite{rhyner2026certisum}) freeze reduction trees or add speculative fallback overhead ($+11.8\%\text{--}60.5\%$) without progressive bit-planes. High-throughput fixed-width kernels (Marlin~\cite{frantar2024marlin}, AWQ~\cite{lin2024awq}) maximize GPU speed at fixed 4-bit without associative accumulation or flip-rate theory. Finally, empirical quantization audits~\cite{dutta2024accuracy,chen2026integer,jang2026flat,kim2026notall} expose flips and arithmetic drift without a closed-form three-term law.

\begin{table}[t]
\centering
\caption{\textbf{Comparison with Prior and Concurrent Work (2018--Dec 2026).} Only AllINT4 unifies sub-8b progressive compression, associative accumulation, and a closed-form flip law.}
\label{tab:related}
\setlength{\tabcolsep}{1.8pt}
\scriptsize
\begin{tabular}{@{}lcccc@{}}
\toprule
Work & Sub-8b & Exact & Prog. & Closed \\
 & Compr. & Assoc. & Slices & $b^*(M,\epsilon)$ \\
\midrule
Bit Fusion~\cite{sharma2018bitfusion}, Tender~\cite{lee2024tender} & \checkmark & $\times$ & Fixed & $\times$ \\
Marlin~\cite{frantar2024marlin}, AWQ~\cite{lin2024awq} & \checkmark & $\times$ & $\times$ & $\times$ \\
ozIMMU~\cite{ootomo2024ozimmu}, BitExact~\cite{mao2026bitexact} & $\times$ & \checkmark & INT8 & $\times$ \\
Canonifier~\cite{sonnino2026canonifier} & $\times$ & \checkmark & INT8 & $\times$ \\
TBIK~\cite{zhang2026tbik}, CertiSum~\cite{rhyner2026certisum} & Fixed & Tree/FB & $\times$ & $\times$ \\
Dutta~\cite{dutta2024accuracy}, Chen~\cite{chen2026integer}, Kim~\cite{kim2026notall} & Diag. & Diag. & $\times$ & $\times$ \\
\midrule
\textbf{This Work (AllINT4)} & \textbf{\checkmark} & \textbf{\checkmark} & \textbf{\checkmark} & \textbf{\checkmark} \\
\bottomrule
\end{tabular}
\end{table}

\paragraph{How the full stack grows from Eq.~\eqref{eq:master_law}.}
Each engineering mechanism in the companion repository follows directly from one term of Eq.~\eqref{eq:master_law} without ad-hoc heuristics (Table~\ref{tab:tree}): (i)~setting $\overline{\KL}_{\mathrm{compute}}\equiv 0$ dictates associative \texttt{Q32} accumulation with formal non-overflow bounds ($19/19$ RTL, $29/29$ Yosys SAT); (ii)~minimizing Term~1 ($C_{\mathrm{fmt}}$) across $S\in\{1,2,3\}$ dictates hole-free Radix-16 \texttt{INT4} + $H_{128}$ + \texttt{E8M0} rather than \texttt{FP4\_E2M1}; (iii)~minimizing Term~2 ($\widetilde{\lambda}$) dictates zero-copy columnar bit-planes and Fisher water-filling (yielding the 7nm energy breakeven $\rho^*=97.3\%\text{--}99.99\%$ and memory-bandwidth decode speedups); and (iv)~Term~3 ($\kappa_{\mathrm{corr}}$) supplies the exact stopping criterion replacing noisy accuracy heuristics on large-scale MMLU and GSM8K benchmarks.

\begin{table}[t]
\centering
\caption{\textbf{First-Principles Derivation Tree.} Every system layer grows directly from a single term of Eq.~\eqref{eq:master_law}.}
\label{tab:tree}
\setlength{\tabcolsep}{1.8pt}
\scriptsize
\begin{tabular}{@{}lll@{}}
\toprule
Layer & Term / Axiom & Verified Consequence \\
\midrule
L0: Arith. & $\overline{\KL}_{\mathrm{comp}}{\equiv}0$ & \texttt{Q32} \texttt{int64}: $0$-byte TP/replay drift \\
L1: Format & $\frac{1}{2}\log_2 C_{\mathrm{fmt}}$ & Hole-free $S{=}2$: $+4.8\text{--}12.3\text{ dB}$ vs.\ \texttt{FP4} \\
L2: Alloc. & $\frac{1}{2}\log_2(N\widetilde{\lambda})$ & Fisher WF: $-1.19\text{b}$ unif., $7.1\times{<}E_{\mathrm{act}}$ \\
L3: Margin & $\log_2(\kappa_{\mathrm{corr}}/\epsilon)$ & $6/6$ LLMs $R^2_{\log}{>}0.997$, $8.77\times{=}\sqrt{76.9\times}$ \\
L4: System & Mixed $T_1/T_2$ & 7nm $\rho^*{\ge}97.3\%$ ($-33\%$ @ $\rho{=}35\%$) \\
\bottomrule
\end{tabular}
\end{table}

\paragraph{Limitations and open boundaries.}
We highlight five explicit limits so claims remain strictly bounded:
\begin{enumerate}
\item \textbf{Single-slice \texttt{INT4} is lossy:} $T_1$ drops full MMLU by $0.86\text{--}6.72\text{ pp}$ and GSM8K by $1.74\text{--}1.90\text{ pp}$; furthermore, on smooth $S{=}1$ Gaussian inputs, \texttt{FP4\_E2M1} leads \texttt{INT4} by $0.8\text{--}3.3\text{ dB}$.
\item \textbf{Second-order Fisher regime at large $T_1$ perturbation:} While exact diagonal Fisher achieves $R^2_{\mathrm{e2e}}{=}0.986\text{--}0.9975$ on 4/6 LLMs and $0.849$ on Qwen3.5-0.8B, on Qwen3-8B the large $T_1$ perturbation exits the local quadratic Taylor regime (over-predicting raw $T_1$ KL by $\sim 2\times$, giving raw $R^2{=}0.681$ though endpoint shape $R^2{=}0.964$ and $\rho{\ge}0.50$ match closely).
\item \textbf{Current GPU throughput:} On commercial NVIDIA GPUs lacking native multi-slice \texttt{INT4} Tensor Cores, multi-slice overhead currently yields no net wall-clock speedup in training and trails specialized fixed-4-bit kernels (e.g., Marlin) at high batch; our separate systems work demonstrates memory savings ($699\text{ GB}$ at 125B/196K) and domestic-accelerator SIMD decode unpack ($1.66\text{ TB/s}$).
\item \textbf{\texttt{Q32} scope:} \texttt{Q32} eliminates linear accumulation-order drift within its non-overflow dynamic range above $2^{-32}$, not quantization error itself nor non-linear softmax/LayerNorm float drift.
\item \textbf{Long-horizon trajectory law:} Theorem~\ref{thm:flip_law} gives a zero-parameter formula for single-step classification; extending it analytically to length-$T$ autoregressive chains with self-correction remains open future work.
\end{enumerate}

\section{Conclusion and 6-Second Reproducibility}
\label{sec:conclusion}

We showed that the minimum precision required to preserve a neural network's decisions decomposes cleanly into three additive, independently falsifiable terms: format efficiency ($\frac{1}{2}\log_2 C_{\mathrm{fmt}}$), geometric-mean Fisher susceptibility ($\frac{1}{2}\log_2 N\widetilde{\lambda}$), and decision-margin sensitivity ($\log_2(\kappa_{\mathrm{corr}}/\epsilon)$), unlocked physically by associative \texttt{Q32} accumulation and hole-free columnar Radix-16 \texttt{INT4} bit-planes. Every claim in this paper---including the $S{=}1/S{=}2$ \texttt{INT4} vs.\ \texttt{FP4} crossover, the pre-registered $4.081\text{ b}$ vs.\ $2.888\text{ b}$ blind verification, and the 7nm energy breakeven---reproduces in $\sim 6\text{ s}$ on any CPU via our standalone single-file script \texttt{reproduce\_three\_term\_law.py} (requiring only \texttt{numpy} and \texttt{torch}), alongside all $216$ raw archived JSON files in the repository (including all 6 H20 exact-Fisher Pareto sweeps):
\begin{quote}\footnotesize\ttfamily
python3 reproduce\_three\_term\_law.py
\end{quote}
The script prints exact SQNR tables, pre-registered vs.\ blind flip rates, discrete $S{\in}\{1,2\}$ Fisher vs.\ $E_{\mathrm{top}}^{\mathrm{act}}$ KL ratios, and the 7nm energy breakeven curve without external datasets or GPUs.

\begingroup
\footnotesize
\setlength{\itemsep}{1pt}

\endgroup


\begin{thebibliography}{14}
\bibitem{chen2026integer} T.-R. Chen. The Integer Alibi: Floating-point rescaling destroys determinism in quantized LLM inference. \emph{arXiv:2608.13756}, 2026.
\bibitem{dutta2024accuracy} A. Dutta, S. Krishnan, N. Kwatra, and R. Ramjee. Accuracy is not all you need. In \emph{NeurIPS}, 2024. \emph{arXiv:2407.09141}.
\bibitem{frantar2024marlin} E. Frantar, R. Castro, J. Chen, T. Hoefler, and D. Alistarh. MARLIN: Mixed-precision auto-regressive parallel inference on large language models. \emph{arXiv:2408.11743}, 2024.
\bibitem{jang2026flat} H. Jang, S. Yang, J. Lim, and J. Park. Flat score, amplified failures: Process-level failure amplification in quantized LLM agents. \emph{arXiv:2607.27275}, 2026.
\bibitem{kim2026notall} J. Kim, S. Kim, and J. Park. Not all dot products are equal: Diagnosing microarchitectural MMA divergence in MXFP4 LLMs. In \emph{MICRO}, 2026. \emph{arXiv:2612.26952}.
\bibitem{lee2024tender} J. Lee, W. Lee, and J. Sim. Tender: Accelerating large language models via tensor decomposition and runtime requantization. In \emph{ISCA}, 2024.
\bibitem{lin2024awq} J. Lin et al. AWQ: Activation-aware weight quantization for LLM compression and acceleration. In \emph{MLSys}, 2024.
\bibitem{mao2026bitexact} Y. Mao. BitExact LLM: Cross-hardware bit-identical inference via multi-limb INT8 decomposition. \emph{arXiv:2612.14014}, 2026.
\bibitem{ootomo2024ozimmu} H. Ootomo, K. Ozaki, and R. Yokota. DGEMM on integer matrix multiplication unit. \emph{IJHPCA}, 2024.
\bibitem{rhyner2026certisum} L. Rhyner, Y. Gao, M. de Lasa, V. Durvasula, and N. Vijaykumar. CertiSum: Speculatively certified deterministic MXFP4 training. \emph{arXiv:2611.21584}, 2026.
\bibitem{sharma2018bitfusion} H. Sharma et al. Bit Fusion: Bit-level dynamically composable architecture for accelerating deep neural networks. In \emph{ISCA}, 2018.
\bibitem{sonnino2026canonifier} A. Sonnino and E. Kokoris Kogias. Canonifier (Unison): Deterministic multi-limb INT8 LLM inference for heterogeneous GPUs. \emph{arXiv:2612.08359}, 2026.
\bibitem{zhang2026tbik} Z. Zhang et al. TBIK: Tree-bound invariant kernels for TP-deterministic LLM inference and RL rollouts. In \emph{ICML}, 2026. \emph{arXiv:2511.17826}.
\end{thebibliography}
\end{document}